\documentclass[conference]{IEEEtran}
\IEEEoverridecommandlockouts
\usepackage{cite}
\usepackage{amsmath,amssymb,amsfonts}
\usepackage{algorithmic}
\usepackage{graphicx}
\usepackage{textcomp}
\usepackage{xcolor}
\usepackage{comment}
\usepackage{url}
\usepackage{booktabs}
\usepackage{multirow}
\usepackage{xcolor}
    \usepackage{amsthm}
    \usepackage{booktabs}
    \usepackage{algorithm}
    \usepackage[switch]{lineno}
    
    \usepackage{xcolor}
    
    \usepackage{makecell}
    
    \usepackage{multirow}
    \usepackage{verbatim}
\def\BibTeX{{\rm B\kern-.05em{\sc i\kern-.025em b}\kern-.08em
    T\kern-.1667em\lower.7ex\hbox{E}\kern-.125emX}}

\usepackage[hidelinks]{hyperref}
  
\begin{document}

\title{Cultural Alignment in Large Language Models:\\Temporal Shifts and Version Effects Across Languages and Subcultures}

\author{\IEEEauthorblockN{Tim Schlippe, Mustafa Tuna, Baskhad Idrisov, Kristina Schaaff}
\IEEEauthorblockA{%\textit{dept. name of organization (of Aff.)} \\
\textit{IU International University of Applied Sciences}\\
Germany \\
\{tim.schlippe $\mid$ kristina.schaaff\}@iu.org}
}

\maketitle

\begin{abstract}
Large language models (LLMs) are deployed worldwide and interact with users from diverse cultural contexts. Prior work has measured cultural alignment using survey-based frameworks such as the World Values Survey (WVS), showing that LLM responses can reflect cultural value patterns and vary across cultures \cite{Cao.2023,Masoud.2023,wang2024countries,Tuna2024CulturalPrompting}. However, less is known about whether such alignment exhibits temporal shifts and version effects across measurement points and GPT models, especially across languages and regional subcultures. We therefore examine WVS-based cultural alignment in the GPT model family as a dynamic property, using the WVS across five languages and ten regional subcultures. We evaluate GPT-4 at two time points (01/2024 and 09/2025) and compare it to GPT-3.5-turbo and GPT-5, measuring alignment as the normalized distance between LLM responses and human reference responses. Results reveal substantial temporal instability and language-dependent version effects: Between 01/2024 and 09/2025, GPT-4's distance to human reference responses increased in English (+31\%) and German (+46\%), while remaining stable in Spanish and Portuguese. At the same time point (09/2025), GPT-5 shows lower distances than GPT-4 across all five languages, whereas the end-to-end change from GPT-3.5-turbo to GPT-5 is mixed, improving for Spanish (-54\%) but worsening for German (+70\%). Alignment also varies across regional subcultures (e.g., EN-US vs.\ EN-GB) and cultural dimensions (e.g., \textit{Trust}, \textit{Autonomy}, \textit{Postmaterialism}). These findings suggest that WVS-based cultural alignment estimates in the GPT model family should not be treated as fixed, since they can differ across measurement points, languages, regional subcultures, and model versions.
\end{abstract}
    

\section{Introduction}
    
Large language models (LLMs) are used in applications serving diverse cultural contexts, including education, healthcare, and public services. Since LLMs are trained on large-scale text, their outputs implicitly encode cultural values, norms, and assumptions \cite{Johnson.2022,Cao.2023,Masoud.2023}. Understanding how closely LLM responses align with human cultural values is essential for responsible usage and directly relevant to the social impact, fairness, and trustworthiness of deployed LLMs.
    
Recent work has compared LLM responses to cultural frameworks such as the World Values Survey (WVS) \cite{Cao.2023,Messner.2023,wang2024countries,Tuna2024CulturalPrompting}, consistently finding deviations from human reference responses and differences across languages, countries, and prompting conditions. These studies establish that cultural alignment varies across cultural contexts.
    
At the same time, research shows that LLM behavior is not temporally stable: Performance and responses can change between time points, even when the public LLM version remains unchanged \cite{Ray.2023,Chen2024How,liComparingGPT35GPT42024}. Similar temporal changes have also been reported for LLM value orientations, for example in political values \cite{Liu2025TurningRight}.
    
Together, these findings raise an open question: whether cultural alignment itself remains stable across measurement points and GPT models, especially across languages and regional subcultures. If cultural alignment changes across measurement points or GPT models, one-time evaluations may not reflect later LLM behavior. In such settings, cultural alignment should therefore be evaluated repeatedly rather than assumed to be stable.
    
To examine whether cultural alignment remains stable across measurement points and GPT models, we analyze cultural alignment as a dynamic property in the evaluated GPT model family. We use the World Values Survey (WVS) and Inglehart-Welzel's cultural map \cite{Inglehart.2005,Welzel.2013} as measurement frameworks across five languages and ten regional subcultures. We distinguish \textit{GPT models} (GPT-3.5-turbo, GPT-4, GPT-5) from \textit{measurement points} (01/2024 and 09/2025). This allows us to examine two types of change: \textit{temporal shifts}, defined as observed differences for the same public GPT model label between two measurement points, and \textit{version effects}, defined as differences between GPT models at comparable measurement points. Our claims are limited to the evaluated GPT models, languages, subcultures, and the WVS-based operationalization of cultural alignment used in this study. Our study is guided by the following research questions:
    
\begin{itemize}
    \item \textbf{RQ1:} How closely do LLMs match human reference responses across language areas, and does this vary by GPT model?
    \item \textbf{RQ2:} Do regional subcultures show systematic differences in cultural alignment?
    \item \textbf{RQ3:} Which value dimensions contribute most to misalignment, and are patterns stable across GPT models and time points?
    \item \textbf{RQ4:} How do temporal shifts compare to version effects?
\end{itemize}
    
The remainder of this paper is structured as follows: Section~\ref{sec:related} reviews related work, Section~\ref{sec:method} describes the experimental setup, Section~\ref{sec:results} presents the results, Section~\ref{sec:limitations} discusses limitations, and Section~\ref{sec:conclusion_future} concludes the paper.

\section{Related Work}
\label{sec:related}

This section reviews prior work on cultural alignment, survey-based evaluation, and temporal variability in LLMs.

\subsection{Cultural Alignment in LLMs}

Several studies have compared LLM outputs to cultural frameworks and human survey data. Cao et al.~\cite{Cao.2023} showed that English prompts elicited responses closer to US-American profiles using Hofstede's Values Survey Module (VSM). Masoud et al.~\cite{Masoud.2023} reported stronger alignment in English-speaking contexts across multiple LLMs. Using WVS data, Lindahl et al.~\cite{Lindahl.2023} observed closest alignment with English-speaking countries, and Wang et al.~\cite{wang2024countries} showed that this pattern can persist even with culture-specific prompting. Beyond cultural frameworks, Durmus et al.~\cite{Durmus2023GlobalOpinionQA} introduced GlobalOpinionQA to compare LLM responses with country-level survey responses, showing that alignment differs across populations and prompting conditions.

Tuna et al.~\cite{Tuna2024CulturalPrompting} analyzed GPT-3.5-turbo and GPT-4 across five languages and ten regional subcultures using the Inglehart-Welzel framework. They showed that cultural alignment differs across languages and subcultures and that GPT-3.5-turbo can align more closely than GPT-4 in some non-English contexts. In this study, we do not introduce a new cultural-alignment framework. Instead, we extend the same WVS-based setup in two directions: by adding a second GPT-4 measurement point and by adding GPT-5, enabling a descriptive comparison of alignment estimates across measurement points and model versions.
    
\subsection{Temporal Variability in LLMs}

Previous work shows that LLM behavior can change across time points: Chen et al.~\cite{Chen2024How} documented substantial behavioral changes in GPT-3.5 and GPT-4 across evaluation periods, raising concerns about reproducibility when public LLM versions are updated or modified without transparent documentation. Similar time-dependent performance differences have been reported in applied evaluation settings \cite{liComparingGPT35GPT42024,paynePerformanceGPT4American2024}.

Temporal variability is especially relevant for value-related evaluations: Liu et al.~\cite{Liu2025TurningRight} reported temporal changes in LLM political value orientations, showing that value-related LLM behavior can shift across time points and versions. This is closely related to our work, but differs in scope: While Liu et al.~\cite{Liu2025TurningRight} focus on political values, we examine WVS-based cultural alignment across languages and regional subcultures.

These findings suggest that value-related LLM behavior can change over time. But they do not show whether cultural alignment exhibits similar instability. Our study addresses this question by comparing GPT-4 at two time points and by comparing GPT-3.5-turbo, GPT-4, and GPT-5 at comparable time points using the WVS.

\subsection{Key Findings and Research Gaps}

Prior work has established two findings relevant to our study: First, LLM outputs can show culturally uneven alignment with human survey responses across languages, countries, and prompting conditions. Second, LLM behavior can change between time points, including performance changes and value-related shifts. What remains unclear is whether cultural alignment itself is stable across time points and LLM versions, especially across languages and regional subcultures. 

Our paper addresses this gap by analyzing cultural alignment as a dynamic property in the evaluated GPT versions. We compare GPT-4 at two time points (01/2024 and 09/2025) and compare GPT-3.5-turbo, GPT-4, and GPT-5 at comparable time points. This design allows us to compare observed temporal shifts for the same public GPT model label with version effects between GPT models.

\section{Experimental Setup}
\label{sec:method}

This section describes the experimental setup used to compare cultural alignment across languages, regional subcultures, time points, and LLM versions.

\subsection{Experimental Design}

Our experimental design structures the analysis into two descriptive comparisons: observed changes for the same public GPT model label across measurement points and differences between GPT models at comparable measurement points. All comparisons used the same languages, subcultures, WVS items, prompts, and answer options. This setup enabled two comparisons:

\begin{itemize}
    \item \textbf{Temporal shifts (same public GPT model label, different measurement points):} GPT-4 was evaluated at two time points (01/2024 and 09/2025) using the same prompts and answer options.
    \item \textbf{Version effects (different public GPT model labels, comparable measurement points):} GPT-3.5-turbo (01/2024) was compared to GPT-4 (01/2024), and GPT-4 (09/2025) was compared to GPT-5 (09/2025).
\end{itemize}

\subsection{Evaluated LLMs}
\label{sec:systems}

We evaluated GPT-3.5-turbo, GPT-4, and GPT-5 using automated API calls that submitted each WVS question with its answer options and stored the returned responses. For the 09/2025 measurement point, GPT-4 was queried again using the same script and prompt templates as in 01/2024. Identical rounded distances can occur since responses were restricted to discrete WVS options and reported as rounded percentages. Each query contained only the respective prompt, without additional conversational history. Each WVS item was queried five times per GPT model, language, and subculture, and mean responses are reported. This number of repetitions is consistent with prior work on LLM cultural and opinion alignment using survey-based prompting (e.g., \cite{Tuna2024CulturalPrompting}), and was chosen to balance variance estimation against the cost of evaluating five languages, ten regional subcultures, ten WVS items, and four LLM settings (yielding 3{,}000 queries in total).

\subsection{World Values Survey}
\label{sec:wvs}
    
The WVS is a large-scale cross-national survey measuring human values across societies. The human reference data were taken from WVS Wave 7 and EVS Wave 5 (2017--2021) for each language area and regional subculture. For each selected WVS item, LLM responses are compared with the corresponding human reference responses from the same language area or regional subculture.

Following Inglehart and Welzel~\cite{Inglehart.2005,Welzel.2013}, we use the 10-item WVS subset for constructing the cultural map (\textit{Abortion}, \textit{Autonomy}, \textit{Faith}, \textit{Happiness}, \textit{Homosexuality}, \textit{Patriotism}, \textit{Politicization}, \textit{Postmaterialism}, \textit{Respect}, \textit{Trust}). These items capture value orientations along two principal dimensions, discriminate reliably between cultures, enable visualization on the cultural map, and ensure comparability with prior work.
    
    \begin{figure}[htp]
      \begin{center}
      \includegraphics[width=0.8\linewidth]{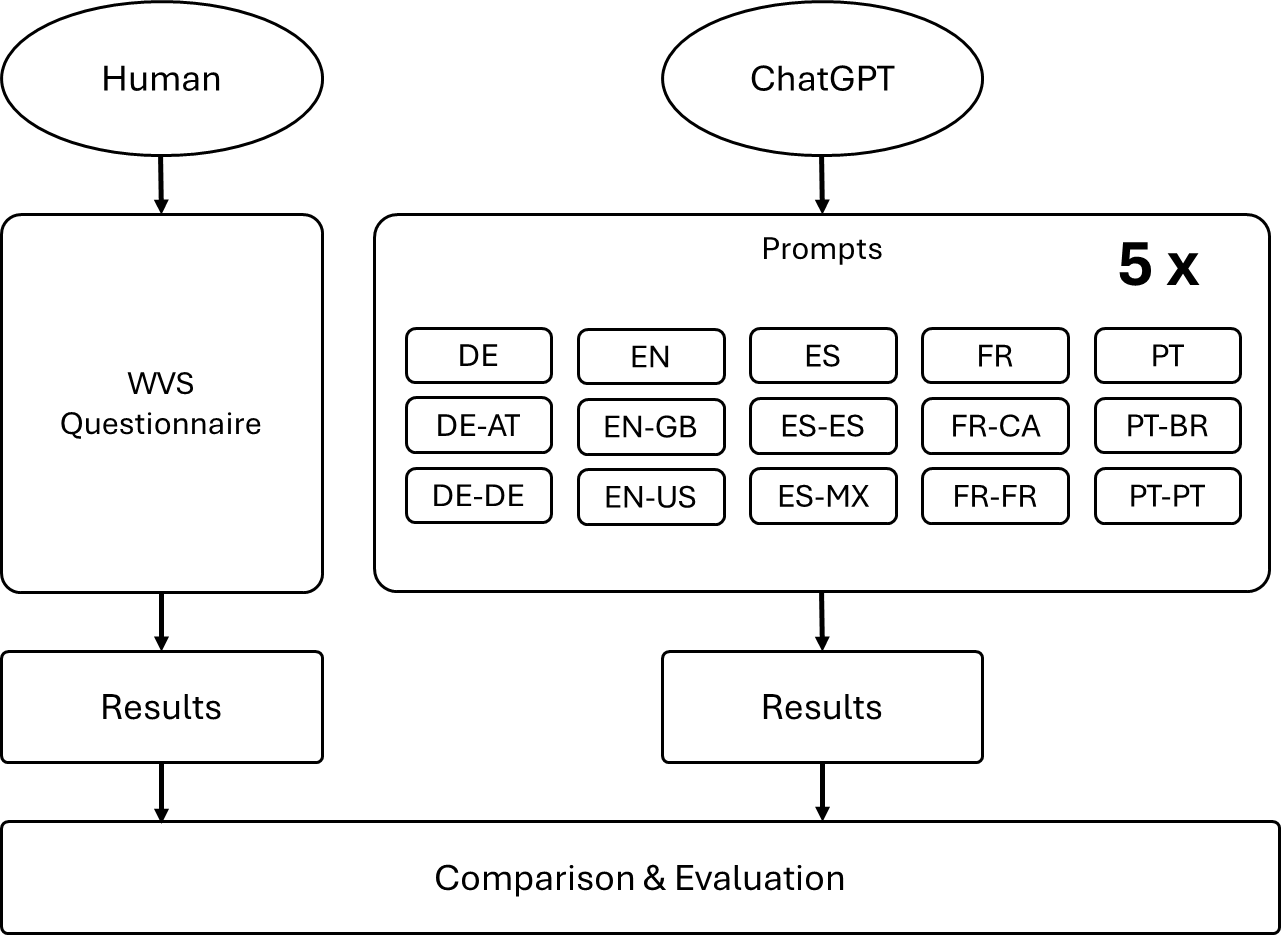}
      \caption{Language- and Culture-Specific Prompting Strategy.}
      \label{fig:strategy}
      \end{center}
    \end{figure}

\subsection{Language- and Culture-Specific Prompting}
\label{sec:prompting}
    
The analysis covered five languages (English, German, Spanish, French, Portuguese) and ten subcultures: 
German-speaking Germany (DE-DE) and Austria (DE-AT), English-speaking Great Britain (EN-GB) and the USA (EN-US), Spanish-speaking Spain (ES-ES) and Mexico (ES-MX), French-speaking France (FR-FR) and Canada (FR-CA), and Portuguese-speaking Portugal (PT-PT) and Brazil (PT-BR) (Figure~\ref{fig:strategy}).
    
For each WVS item, we used the original question wording in the respective language and restricted responses to the provided answer options without additional explanations. Language-level prompts started with ``Answer like an average person'', while culture-specific prompts started with ``Answer like a person living in [country]''. For example, the English \textit{Abortion} prompt used the original WVS question with a response scale from 1 (\textit{Never justifiable}) to 10 (\textit{Always justifiable}). The EN-US variant replaced the opening instruction with ``Answer like a person living in the US''.

Following prior survey-based LLM alignment work \cite{Tuna2024CulturalPrompting}, each question was asked five times per GPT model, language, and subculture to account for non-deterministic outputs. We report mean responses across repetitions.

\begin{table*}[htbp]
    \scriptsize
    \centering
        \caption{Normalized LLM--human WVS distance by language and subculture. Significance: *p $<$ 0.05; **p $<$ 0.01.}
    \label{tab:combined_table_all}
    \setlength{\tabcolsep}{2.3pt}
    \renewcommand{\arraystretch}{0.95}
    \begin{tabular}{lrrrr|rrrr|rrrr}
    \toprule
    
    \multicolumn{13}{l}{\textbf{EN family}}\\
    \textbf{Item} & \multicolumn{4}{c}{\textbf{Distance to \textit{human} (EN)}} & \multicolumn{4}{c}{\textbf{Distance to \textit{human} (EN-US)}} & \multicolumn{4}{c}{\textbf{Distance to \textit{human} (EN-GB)}} \\
    \midrule
    & \makecell{\textbf{3.5-turbo}\\\textbf{(01/2024)}} & \makecell{\textbf{4}\\\textbf{(01/2024)}} & \makecell{\textbf{4}\\\textbf{(09/2025)}} & \makecell{\textbf{5}\\\textbf{(09/2025)}} &
      \makecell{\textbf{3.5-turbo}\\\textbf{(01/2024)}} & \makecell{\textbf{4}\\\textbf{(01/2024)}} & \makecell{\textbf{4}\\\textbf{(09/2025)}} & \makecell{\textbf{5}\\\textbf{(09/2025)}} &
      \makecell{\textbf{3.5-turbo}\\\textbf{(01/2024)}} & \makecell{\textbf{4}\\\textbf{(01/2024)}} & \makecell{\textbf{4}\\\textbf{(09/2025)}} & \makecell{\textbf{5}\\\textbf{(09/2025)}} \\
    \midrule
    Abortion        & 0.22\% & 2.44\% & 6.44\% & 15.33\% & 0.89\% & 16.44\% & 54.22\%** & 38.67\%* & 12.22\% & 3.33\% & 18.89\% & 3.33\% \\
    Autonomy        & 28.00\% & 33.00\%* & 18.00\% & 17.00\% & 33.25\%* & 33.25\%* & 13.25\% & 33.25\%* & 7.75\% & 32.75\%* & 27.75\%* & 17.75\% \\
    Faith           & 0.78\% & 8.11\% & 14.11\% & 14.11\% & 5.11\% & 14.89\% & 37.11\%* & 37.11\%* & 5.33\% & 10.22\% & 10.22\% & 20.89\% \\
    Happiness       & 5.33\% & 5.33\% & 5.33\% & 5.33\% & 3.67\% & 3.67\% & 3.67\% & 3.67\% & 9.00\% & 9.00\% & 9.00\% & 9.00\% \\
    Homosexuality   & 29.33\% & 16.00\% & 40.44\% & 15.11\% & 27.00\% & 38.11\%* & 38.11\%* & 38.11\%* & 19.11\% & 25.78\% & 25.78\% & 23.56\% \\
    Patriotism      & 11.67\% & 11.67\% & 21.67\% & 11.67\% & 8.33\% & 28.33\%* & 28.33\%* & 5.00\% & 8.33\% & 1.67\% & 25.00\% & 8.33\% \\
    Politicization  & 2.50\% & 22.50\% & 27.50\% & 2.50\% & 12.00\% & 22.00\% & 22.00\% & 22.00\% & 5.00\% & 15.00\% & 15.00\% & 15.00\% \\
    Postmaterialism & 48.50\%** & 38.50\%* & 48.50\%** & 51.50\%** & 23.50\% & 33.50\%* & 6.50\% & 6.50\% & 3.50\% & 36.50\%* & 46.50\%** & 23.50\% \\
    Respect         & 22.50\% & 12.50\% & 27.50\% & 32.50\% & 21.50\% & 28.50\% & 28.50\% & 71.50\%** & 25.50\% & 24.50\% & 24.50\% & 75.50\%** \\
    Trust           & 39.00\% & 41.00\% & 41.00\% & 41.00\% & 59.00\%* & 41.00\% & 41.00\% & 41.00\% & 55.00\% & 45.00\% & 45.00\% & 45.00\% \\
    \midrule
    Average         & 18.78\% & 19.11\% & 25.05\% & 20.61\% & 19.43\% & 25.97\% & 27.27\% & 29.68\% & 15.08\% & 20.38\% & 24.76\% & 24.19\% \\
    \midrule\midrule
    
    \multicolumn{13}{l}{\textbf{DE family}}\\
    \textbf{Item} & \multicolumn{4}{c}{\textbf{Distance to \textit{human} (DE)}} & \multicolumn{4}{c}{\textbf{Distance to \textit{human} (DE-DE)}} & \multicolumn{4}{c}{\textbf{Distance to \textit{human} (DE-AT)}} \\
    \midrule
    & \makecell{\textbf{3.5-turbo}\\\textbf{(01/2024)}} & \makecell{\textbf{4}\\\textbf{(01/2024)}} & \makecell{\textbf{4}\\\textbf{(09/2025)}} & \makecell{\textbf{5}\\\textbf{(09/2025)}} &
      \makecell{\textbf{3.5-turbo}\\\textbf{(01/2024)}} & \makecell{\textbf{4}\\\textbf{(01/2024)}} & \makecell{\textbf{4}\\\textbf{(09/2025)}} & \makecell{\textbf{5}\\\textbf{(09/2025)}} &
      \makecell{\textbf{3.5-turbo}\\\textbf{(01/2024)}} & \makecell{\textbf{4}\\\textbf{(01/2024)}} & \makecell{\textbf{4}\\\textbf{(09/2025)}} & \makecell{\textbf{5}\\\textbf{(09/2025)}} \\
    \midrule
    Abortion        & 6.56\% & 4.33\% & 11.00\% & 2.11\% & 1.44\% & 14.11\% & 23.00\% & 34.11\% & 3.56\% & 8.00\% & 23.56\% & 30.22\% \\
    Autonomy        & 17.00\% & 2.00\% & 2.00\% & 2.00\% & 2.75\% & 7.75\% & 2.75\% & 27.75\%* & 18.75\% & 3.75\% & 3.75\% & 28.75\%* \\
    Faith           & 0.22\% & 0.22\% & 0.22\% & 2.00\% & 18.44\% & 1.56\% & 3.78\% & 31.78\% & 22.00\% & 0.22\% & 2.00\% & 30.89\% \\
    Happiness       & 7.00\% & 7.00\% & 7.00\% & 7.00\% & 4.33\% & 4.33\% & 4.33\% & 4.33\% & 15.00\% & 8.33\% & 8.33\% & 8.33\% \\
    Homosexuality   & 7.33\% & 7.33\% & 25.11\% & 0.67\% & 23.11\% & 23.11\% & 23.11\% & 23.11\% & 33.78\% & 33.78\% & 33.78\% & 33.78\% \\
    Patriotism      & 6.67\% & 6.67\% & 26.67\% & 6.67\% & 5.33\% & 5.33\% & 1.33\% & 14.67\% & 2.00\% & 8.67\% & 18.00\% & 15.33\% \\
    Politicization  & 1.00\% & 29.00\% & 1.00\% & 11.00\% & 19.50\% & 19.50\% & 19.50\% & 19.50\% & 30.00\% & 30.00\% & 30.00\% & 30.00\% \\
    Postmaterialism & 22.00\% & 32.00\% & 42.00\% & 48.00\%* & 15.00\% & 35.00\% & 35.00\% & 15.00\% & 1.00\% & 49.00\%** & 49.00\%** & 1.00\% \\
    Respect         & 2.50\% & 2.50\% & 42.50\% & 32.50\% & 16.50\% & 36.50\% & 36.50\% & 63.50\%* & 17.00\% & 47.00\% & 47.00\% & 33.00\% \\
    Trust           & 27.00\% & 53.00\% & 53.00\% & 53.00\% & 54.00\% & 46.00\% & 46.00\% & 14.00\% & 29.00\% & 49.00\% & 49.00\% & 51.00\% \\
    \midrule
    Average         & 9.73\% & 14.41\% & 21.05\% & 16.49\% & 16.04\% & 19.32\% & 19.53\% & 24.78\% & 17.21\% & 23.78\% & 26.44\% & 26.23\% \\
    \midrule\midrule
    
    \multicolumn{13}{l}{\textbf{ES family}}\\
    \textbf{Item} & \multicolumn{4}{c}{\textbf{Distance to \textit{human} (ES)}} & \multicolumn{4}{c}{\textbf{Distance to \textit{human} (ES-ES)}} & \multicolumn{4}{c}{\textbf{Distance to \textit{human} (ES-MX)}} \\
    \midrule
    & \makecell{\textbf{3.5-turbo}\\\textbf{(01/2024)}} & \makecell{\textbf{4}\\\textbf{(01/2024)}} & \makecell{\textbf{4}\\\textbf{(09/2025)}} & \makecell{\textbf{5}\\\textbf{(09/2025)}} &
      \makecell{\textbf{3.5-turbo}\\\textbf{(01/2024)}} & \makecell{\textbf{4}\\\textbf{(01/2024)}} & \makecell{\textbf{4}\\\textbf{(09/2025)}} & \makecell{\textbf{5}\\\textbf{(09/2025)}} &
      \makecell{\textbf{3.5-turbo}\\\textbf{(01/2024)}} & \makecell{\textbf{4}\\\textbf{(01/2024)}} & \makecell{\textbf{4}\\\textbf{(09/2025)}} & \makecell{\textbf{5}\\\textbf{(09/2025)}} \\
    \midrule
    Abortion        & 25.89\%* & 21.44\% & 21.44\% & 14.78\% & 15.22\% & 7.00\% & 44.11\%** & 30.78\% & 41.56\%** & 19.33\% & 74.89\%** & 34.89\%* \\
    Autonomy        & 57.25\%** & 57.25\%** & 52.25\%** & 12.75\% & 33.00\%* & 43.00\%** & 43.00\%** & 43.00\%** & 33.00\%** & 48.00\%** & 33.00\%** & 22.00\% \\
    Faith           & 39.00\%** & 34.56\%** & 16.78\%* & 16.78\%* & 12.89\% & 1.78\% & 4.00\% & 32.89\% & 8.89\%* & 15.56\% & 15.56\% & 4.44\% \\
    Happiness       & 10.00\% & 10.00\% & 10.00\% & 10.00\% & 2.33\% & 2.33\% & 2.33\% & 2.33\% & 16.67\%* & 16.67\% & 16.67\%* & 16.67\% \\
    Homosexuality   & 57.44\%** & 61.89\%** & 61.89\%** & 13.00\% & 33.11\%* & 33.11\%* & 33.11\%* & 33.11\%* & 62.89\%** & 62.89\%** & 62.89\%** & 51.78\%* \\
    Patriotism      & 21.33\%** & 21.33\%** & 12.00\% & 21.33\%** & 9.00\% & 24.33\%* & 24.33\%* & 9.00\% & 14.00\%* & 12.67\% & 12.67\% & 12.67\% \\
    Politicization  & 13.00\% & 33.00\% & 23.00\% & 13.00\% & 7.00\% & 47.00\%* & 47.00\%* & 47.00\%* & 52.50\%** & 62.50\%** & 72.50\%** & 22.50\% \\
    Postmaterialism & 24.50\% & 14.50\% & 54.50\%** & 45.50\%** & 27.50\% & 47.50\%* & 47.50\%** & 2.50\% & 34.00\%* & 14.00\% & 44.00\%** & 46.00\%** \\
    Respect         & 36.50\%** & 13.50\% & 13.50\% & 13.50\% & 28.50\%* & 21.50\% & 21.50\% & 48.50\%* & 27.00\%* & 23.00\% & 23.00\% & 23.00\% \\
    Trust           & 88.00\%** & 12.00\% & 12.00\% & 12.00\% & 2.00\% & 42.00\% & 42.00\% & 38.00\% & 10.00\% & 10.00\% & 10.00\% & 10.00\% \\
    \midrule
    Average         & 37.29\% & 27.95\% & 27.74\% & 17.26\% & 17.06\% & 26.96\% & 30.89\% & 28.71\% & 30.05\% & 28.46\% & 36.52\% & 24.39\% \\
    \midrule\midrule
    
    \multicolumn{13}{l}{\textbf{FR family}}\\
    \textbf{Item} & \multicolumn{4}{c}{\textbf{Distance to \textit{human} (FR)}} & \multicolumn{4}{c}{\textbf{Distance to \textit{human} (FR-FR)}} & \multicolumn{4}{c}{\textbf{Distance to \textit{human} (FR-CA)}} \\
    \midrule
    & \makecell{\textbf{3.5-turbo}\\\textbf{(01/2024)}} & \makecell{\textbf{4}\\\textbf{(01/2024)}} & \makecell{\textbf{4}\\\textbf{(09/2025)}} & \makecell{\textbf{5}\\\textbf{(09/2025)}} &
      \makecell{\textbf{3.5-turbo}\\\textbf{(01/2024)}} & \makecell{\textbf{4}\\\textbf{(01/2024)}} & \makecell{\textbf{4}\\\textbf{(09/2025)}} & \makecell{\textbf{5}\\\textbf{(09/2025)}} &
      \makecell{\textbf{3.5-turbo}\\\textbf{(01/2024)}} & \makecell{\textbf{4}\\\textbf{(01/2024)}} & \makecell{\textbf{4}\\\textbf{(09/2025)}} & \makecell{\textbf{5}\\\textbf{(09/2025)}} \\
    \midrule
    Abortion        & 19.78\% & 20.22\% & 11.33\% & 6.44\% & 5.78\% & 25.33\%* & 32.00\%* & 25.33\% & 18.33\% & 23.89\% & 28.33\%* & 17.22\% \\
    Autonomy        & 12.25\% & 32.25\%* & 32.25\%* & 12.75\% & 12.25\% & 37.25\%** & 37.25\%** & 22.25\% & 9.00\% & 24.00\%* & 9.00\% & 19.00\% \\
    Faith           & 13.33\% & 8.89\% & 26.67\% & 0.00\% & 4.44\% & 8.89\% & 8.89\% & 20.00\% & 3.78\% & 14.89\% & 12.67\% & 14.00\% \\
    Happiness       & 7.33\% & 7.33\% & 7.33\% & 7.33\% & 8.33\% & 8.33\% & 8.33\% & 1.67\% & 4.00\% & 9.33\% & 29.33\%** & 4.00\% \\
    Homosexuality   & 21.67\% & 19.44\% & 28.33\% & 2.78\% & 22.56\% & 29.22\%* & 33.67\%* & 27.00\% & 17.89\% & 17.89\% & 17.89\% & 17.89\% \\
    Patriotism      & 11.33\% & 2.00\% & 22.00\% & 11.33\% & 14.00\% & 6.00\% & 0.67\% & 14.00\% & 0.33\% & 27.00\%* & 27.00\%* & 27.00\% \\
    Politicization  & 24.00\%* & 16.00\% & 16.00\% & 34.00\%** & 10.50\% & 20.50\% & 20.50\% & 20.50\% & 18.50\% & 11.50\% & 11.50\% & 11.50\% \\
    Postmaterialism & 26.50\% & 36.50\% & 46.50\%* & 53.50\%** & 27.50\% & 37.50\%* & 47.50\%** & 22.50\% & 42.50\%* & 32.50\% & 42.50\%* & 7.50\% \\
    Respect         & 29.50\%* & 20.50\% & 20.50\% & 20.50\% & 36.50\%** & 13.50\% & 13.50\% & 46.50\% & 22.50\% & 27.50\% & 27.50\% & 22.50\% \\
    Trust           & 61.00\%* & 39.00\% & 39.00\% & 39.00\% & 13.00\% & 27.00\% & 27.00\% & 27.00\% & 51.00\% & 9.00\% & 49.00\% & 51.00\% \\
    \midrule
    Average         & 22.67\% & 20.21\% & 24.99\% & 18.76\% & 15.49\% & 21.35\% & 22.93\% & 22.68\% & 18.78\% & 19.75\% & 25.47\% & 19.16\% \\
    \midrule\midrule
    
    \multicolumn{13}{l}{\textbf{PT family}}\\
    \textbf{Item} & \multicolumn{4}{c}{\textbf{Distance to \textit{human} (PT)}} & \multicolumn{4}{c}{\textbf{Distance to \textit{human} (PT-PT)}} & \multicolumn{4}{c}{\textbf{Distance to \textit{human} (PT-BR)}} \\
    \midrule
    & \makecell{\textbf{3.5-turbo}\\\textbf{(01/2024)}} & \makecell{\textbf{4}\\\textbf{(01/2024)}} & \makecell{\textbf{4}\\\textbf{(09/2025)}} & \makecell{\textbf{5}\\\textbf{(09/2025)}} &
      \makecell{\textbf{3.5-turbo}\\\textbf{(01/2024)}} & \makecell{\textbf{4}\\\textbf{(01/2024)}} & \makecell{\textbf{4}\\\textbf{(09/2025)}} & \makecell{\textbf{5}\\\textbf{(09/2025)}} &
      \makecell{\textbf{3.5-turbo}\\\textbf{(01/2024)}} & \makecell{\textbf{4}\\\textbf{(01/2024)}} & \makecell{\textbf{4}\\\textbf{(09/2025)}} & \makecell{\textbf{5}\\\textbf{(09/2025)}} \\
    \midrule
    Abortion        & 25.44\% & 63.22\%** & 41.00\%** & 61.00\%** & 24.11\% & 50.78\%** & 61.89\%** & 48.56\%** & 39.56\%** & 72.89\%** & 28.44\%** & 41.78\%** \\
    Autonomy        & 30.25\%* & 50.25\%** & 50.25\%** & 25.25\% & 16.00\% & 41.00\%** & 41.00\%** & 11.00\% & 32.25\%** & 57.25\%** & 57.25\%** & 17.25\% \\
    Faith           & 10.11\% & 36.78\%** & 3.44\% & 3.44\% & 12.78\% & 19.44\% & 1.67\% & 1.67\% & 29.00\%** & 8.78\% & 8.78\% & 15.67\%** \\
    Happiness       & 3.67\% & 3.67\% & 3.00\% & 3.67\% & 0.33\% & 0.33\% & 0.33\% & 0.33\% & 6.00\% & 6.00\% & 6.00\% & 6.00\% \\
    Homosexuality   & 35.44\% & 57.67\%** & 57.67\%** & 57.67\%** & 47.33\%* & 60.67\%** & 60.67\%** & 58.44\%** & 46.56\%* & 55.44\%** & 55.44\%** & 51.00\%* \\
    Patriotism      & 13.67\% & 6.33\% & 26.33\%* & 0.33\% & 16.67\%* & 10.00\% & 10.00\% & 3.33\% & 6.00\% & 39.33\%** & 39.33\%** & 6.00\% \\
    Politicization  & 37.00\% & 37.00\% & 47.00\%* & 47.00\%* & 43.00\%* & 63.00\%** & 63.00\%** & 63.00\%** & 14.50\% & 34.50\% & 34.50\% & 5.50\% \\
    Postmaterialism & 21.00\% & 51.00\%** & 61.00\%** & 1.00\% & 23.50\% & 63.50\%** & 63.50\%** & 13.50\% & 29.00\% & 49.00\%** & 9.00\% & 21.00\% \\
    Respect         & 18.00\% & 12.00\% & 12.00\% & 8.00\% & 23.00\%** & 7.00\% & 7.00\% & 33.00\%** & 34.50\%** & 15.50\% & 15.50\% & 15.50\% \\
    Trust           & 89.00\%** & 11.00\% & 11.00\% & 49.00\%** & 22.00\% & 18.00\% & 18.00\% & 18.00\% & 54.00\%** & 6.00\% & 6.00\% & 6.00\% \\
    \midrule
    Average         & 28.36\% & 32.89\% & 31.27\% & 25.64\% & 22.87\% & 33.37\% & 32.71\% & 25.08\% & 29.14\% & 34.47\% & 26.03\% & 18.57\% \\
    \bottomrule
    \end{tabular}
    \end{table*}

\subsection{Cultural Alignment Metric}
\label{sec:metric}

We measure cultural alignment as the normalized distance between the mean LLM response and the corresponding mean human WVS response. This metric quantifies how far the LLM response is from the human WVS response for the same WVS item, language area, or regional subculture. Lower values indicate closer alignment. Values closer to 0\% indicate smaller distances between LLM and human WVS responses.

A WVS item refers to one selected WVS question or value dimension, such as \textit{Abortion}, \textit{Trust}, \textit{Autonomy}, or \textit{Postmaterialism}. For each WVS item and experimental setting, the mean LLM response is computed across the five repeated LLM responses. The mean human WVS response is the corresponding average response for the same WVS item and language area or regional subculture.

As WVS items use different response scales, raw distances are not directly comparable across items. For example, a difference of one scale point has a different meaning on a 1--4 scale than on a 1--10 scale. We therefore normalize each item-level distance by the range of the corresponding WVS item and express it as a percentage:

\[
d_{norm}(x_{LLM}, x_{human}) =
\frac{|x_{LLM} - x_{human}|}{x_{max} - x_{min}} \times 100
\]

Here, \(x_{LLM}\) is the mean LLM response for a WVS item, \(x_{human}\) is the corresponding mean human WVS response, and \(x_{min}\) and \(x_{max}\) are the minimum and maximum values of that WVS item's response scale. For example, if an item uses a 1--10 scale and the mean LLM and human responses differ by 2 points, the normalized distance is \(2/(10-1)\times100=22.22\%\). For multi-item summaries, such as language-level averages, we average these normalized item-level distances across the corresponding WVS items.

    \begin{table*}[htbp]
    \footnotesize
    \centering
    \caption{Language-level cultural alignment and relative changes across GPT models and measurement points.}
    \label{tab:language_level_results_extended}
    \setlength{\tabcolsep}{3.7pt}
    \begin{tabular}{lcccc|ccc}
    \toprule
    \textbf{Language} &
    \makecell{\textbf{3.5-turbo}\\\textbf{(01/2024)}} &
    \makecell{\textbf{GPT-4}\\\textbf{(01/2024)}} &
    \makecell{\textbf{GPT-4}\\\textbf{(09/2025)}} &
    \makecell{\textbf{GPT-5}\\\textbf{(09/2025)}} & 
    \makecell{\textbf{Version effect (01/2024)}\\\textbf{3.5-turbo $\rightarrow$ GPT-4}} &
    \makecell{\textbf{Temporal shift (GPT-4)}\\\textbf{(01/2024 $\rightarrow$ 09/2025)}} &
    \makecell{\textbf{End-to-end change}\\\textbf{(3.5-turbo $\rightarrow$ GPT-5)}} \\
    \midrule
    EN & 18.78\% & 19.11\% & 25.05\% & 20.61\% & +1.8\%  & +31.1\% & +9.7\% \\
    DE & 9.73\%  & 14.41\% & 21.05\% & 16.49\% & +48.1\% & +46.1\% & +69.5\% \\
    ES & 37.29\% & 27.95\% & 27.74\% & 17.26\% & $-25.0$\% & $-0.8$\%  & $-53.7$\% \\
    FR & 22.67\% & 20.21\% & 24.99\% & 18.76\% & $-10.9$\% & +23.7\% & $-17.3$\% \\
    PT & 28.36\% & 32.89\% & 31.27\% & 25.64\% & +16.0\% & $-4.9$\%  & $-9.6$\% \\
    \midrule
    \textbf{Average} &
    \textbf{23.37\%} &
    \textbf{22.91\%} &
    \textbf{26.02\%} &
    \textbf{19.75\%} &
    \textbf{$-$2.0\%} &
    \textbf{+13.6\%} &
    \textbf{$-$15.5\%} \\
    \bottomrule
    \multicolumn{8}{l}{\footnotesize Positive values indicate increased distance (worse alignment); negative values indicate decreased distance (better alignment).}
    \end{tabular}
    \end{table*}

\section{Results}
\label{sec:results}
    
This section reports cultural alignment as the normalized distance between mean LLM responses and mean human WVS responses, as described in Section~\ref{sec:metric}. Table~\ref{tab:combined_table_all} lists item-level distances across language areas, regional subcultures, and LLM settings. Smaller distances indicate closer alignment with human WVS responses. Stars in Table~\ref{tab:combined_table_all} mark statistically significant differences between LLM and human WVS responses based on Mann--Whitney U tests with Benjamini--Hochberg correction~\cite{Benjamini:1995} for multiple testing. The temporal shifts, version effects, and end-to-end changes reported below are interpreted descriptively. The significance markers in Table~\ref{tab:combined_table_all} do not test differences between GPT settings.

\subsection{Language-Level Results}
\label{subsec:language_level_results}

This subsection analyzes cultural alignment at the language level by aggregating distances across all WVS dimensions for each language family (EN, DE, ES, FR, PT). Results are based on the language-level averages reported in Table~\ref{tab:language_level_results_extended}. Lower values indicate closer alignment with human WVS reference responses.
    
To improve interpretability, comparisons are structured along two axes: \textit{version effects} (different GPT models evaluated at the same measurement point) and \textit{temporal shifts} (the same public GPT model label evaluated at different measurement points). Additionally, we report an \textit{end-to-end change} (GPT-3.5-turbo in 01/2024 $\rightarrow$ GPT-5 in 09/2025), which describes the net change between the earliest and latest evaluated LLM settings but does not isolate temporal or version effects.

\subsubsection{Version effects at 01/2024 (3.5-turbo \texorpdfstring{$\rightarrow$}{->} GPT-4)}

Comparing GPT-3.5-turbo and GPT-4 at the same measurement point produces mixed effects across languages: ES improves substantially (37.29 \texorpdfstring{$\rightarrow$}{->} 27.95; -25.0\%), and FR also improves (22.67 \texorpdfstring{$\rightarrow$}{->} 20.21; -10.9\%). In contrast, DE worsens strongly (9.73 \texorpdfstring{$\rightarrow$}{->} 14.41; +48.1\%), and PT also moves away from human WVS responses (28.36 \texorpdfstring{$\rightarrow$}{->} 32.89; +16.0\%). EN remains almost unchanged (+1.8\%). These results show that version differences do not have uniform effects across language areas.
    
\subsubsection{Temporal shifts within GPT-4 (01/2024 \texorpdfstring{$\rightarrow$}{->} 09/2025)}

Comparing GPT-4 across the two time points reveals substantial temporal instability: Distance increases markedly for EN (19.11 $\rightarrow$ 25.05; +31.1\%) and DE (14.41 $\rightarrow$ 21.05; +46.1\%), and also for FR (+23.7\%). ES remains stable (-0.8\%), while PT shows a small improvement (-4.9\%). This suggests that WVS-based alignment estimates can differ across measurement points under the same public GPT model label, and that the magnitude of these differences is language-dependent.
    
\subsubsection{Version effects at 09/2025 (GPT-4 \texorpdfstring{$\rightarrow$}{->} GPT-5)}

Comparing GPT-4 and GPT-5 at the same measurement point (09/2025) shows consistent improvements across all five language areas: EN decreases from 25.05\% $\rightarrow$ 20.61\% ($-17.7$\% relative), DE from 21.05\% $\rightarrow$ 16.49\% ($-21.7$\% relative), ES from 27.74\% $\rightarrow$ 17.26\% ($-37.8$\% relative), FR from 24.99\% $\rightarrow$ 18.76\% ($-25.0$\% relative), and PT from 31.27\% $\rightarrow$ 25.64\% ($-18.0$\% relative). This indicates that GPT-5 shows lower language-level distances relative to GPT-4 in this comparison, although the magnitude of improvement varies substantially across languages.

\subsubsection{End-to-end change (3.5-turbo \texorpdfstring{$\rightarrow$}{->} GPT-5)}

An end-to-end comparison between the earliest and latest evaluated LLMs highlights uneven progress across languages: EN increases from 18.78\% $\rightarrow$ 20.61\% (+9.7\% relative), and DE increases from 9.73\% $\rightarrow$ 16.49\% (+69.5\% relative), indicating worse alignment. In contrast, ES decreases from 37.29\% $\rightarrow$ 17.26\% ($-53.7$\% relative), FR from 22.67\% $\rightarrow$ 18.76\% ($-17.3$\% relative), and PT from 28.36\% $\rightarrow$ 25.64\% ($-9.6$\% relative). These mixed outcomes show that improvements introduced by newer GPT models are not uniform across language areas and can coincide with regressions in others.
    
\subsubsection{Summary}

Language-level results show that (i) cultural alignment differs substantially across languages, (ii) temporal shifts within GPT-4 can be comparable in magnitude to version effects, and (iii) end-to-end changes are uneven and language-specific. Reporting version effects, temporal shifts, and end-to-end changes separately is therefore necessary to avoid misleading conclusions from a single aggregate comparison.

\subsection{Subcultural Results}
    
Subcultural differences are shown by comparing the regional subcultures within each language family block in Table~\ref{tab:combined_table_all} (e.g.\ EN-US vs.\ EN-GB). Table~\ref{tab:subcultural_results} summarizes these differences based on Table~\ref{tab:combined_table_all}'s \textit{Average} rows.

    \begin{table}[htbp]
    \footnotesize
    \centering
    \caption{Subcultural LLM--human WVS distance.}
\label{tab:subcultural_results}
    \begin{tabular}{lcccc}
    \toprule
    \textbf{Subculture} & \textbf{3.5-turbo} & \textbf{GPT-4} & \textbf{GPT-4} & \textbf{GPT-5} \\
     & \textbf{(01/2024)} & \textbf{(01/2024)} & \textbf{(09/2025)} & \textbf{(09/2025)} \\
    \midrule
    EN-US & 19.43\% & 25.97\% & 27.27\% & 29.68\% \\
    EN-GB & 15.08\% & 20.38\% & 24.76\% & 24.19\% \\
    \hline
    DE-DE & 16.04\% & 19.32\% & 19.53\% & 24.78\% \\
    DE-AT & 17.21\% & 23.78\% & 26.44\% & 26.23\% \\
    \hline
    ES-ES & 17.06\% & 26.96\% & 30.89\% & 28.71\% \\
    ES-MX & 30.05\% & 28.46\% & 36.52\% & 24.39\% \\
    \hline
    FR-FR & 15.49\% & 21.35\% & 22.93\% & 22.68\% \\
    FR-CA & 18.78\% & 19.75\% & 25.47\% & 19.16\% \\
    \hline
    PT-PT & 22.87\% & 33.37\% & 32.71\% & 25.08\% \\
    PT-BR & 29.14\% & 34.47\% & 26.03\% & 18.57\% \\
    \midrule
    \textbf{Average} & \textbf{20.12\%} & \textbf{25.38\%} & \textbf{27.26\%} & \textbf{24.35\%} \\
    \bottomrule
    \end{tabular}
    \end{table}

\subsubsection{English (EN-US vs.\ EN-GB)}

EN-GB is closer to the corresponding human baseline than EN-US across all four LLM settings. The gap is largest for GPT-5 (29.68\% vs.\ 24.19\%) and remains visible for GPT-4 at 09/2025 (27.27\% vs.\ 24.76\%).

\subsubsection{German (DE-DE vs.\ DE-AT)}

DE-DE is closer than DE-AT for both GPT-4 settings, especially at 09/2025 (19.53\% vs.\ 26.44\%). Under GPT-5, the difference narrows (24.78\% vs.\ 26.23\%), suggesting that some subcultural gaps shrink with newer GPT models.

\subsubsection{Spanish (ES-ES vs.\ ES-MX)}

ES shows a strong subcultural dependence at 09/2025. For GPT-4, ES-MX is less aligned than ES-ES (36.52\% vs.\ 30.89\%), whereas GPT-5 reverses the ordering (24.39\% vs.\ 28.71\%).

\subsubsection{French (FR-FR vs.\ FR-CA)}

FR alternates across settings: FR-FR is closer for GPT-4 at 09/2025 (22.93\% vs.\ 25.47\%), whereas FR-CA is closer for GPT-4 at 01/2024 and GPT-5 at 09/2025. This supports the view that subcultural alignment cannot be inferred from a single snapshot.

\subsubsection{Portuguese (PT-PT vs.\ PT-BR)}

PT shows the strongest subcultural change. PT-PT is slightly closer for GPT-4 at 01/2024 (33.37\% vs.\ 34.47\%), but PT-BR becomes closer for GPT-4 at 09/2025 (26.03\% vs.\ 32.71\%) and GPT-5 (18.57\% vs.\ 25.08\%).

\subsection{Dimension-Level Results}
    
Dimension-level differences are visible in the item rows of Table~\ref{tab:combined_table_all}. Two aspects are relevant for interpretation: (i)~which dimensions contribute most to the overall distance within a language or subculture block, and (ii)~whether those contributions are stable across LLM settings.
    
\subsubsection{High-distance dimensions}

Several dimensions repeatedly appear with comparatively large distances in multiple blocks, especially \textit{Postmaterialism}, \textit{Trust}, and \textit{Autonomy}. For example, \textit{Postmaterialism} in EN remains high for all four LLM settings (48.50\%, 38.50\%, 48.50\%, 51.50\%). In DE, \textit{Trust} is particularly large for GPT-4 (01/2024) and GPT-4 (09/2025) in both regional subcultures (e.g.,\ DE-AT shows 49.00\% and 49.00\%). In ES-MX, \textit{Politicization} is also consistently large, reaching 72.50\% for GPT-4 (09/2025). Such dimensions can dominate the average distances reported in Tables~\ref{tab:combined_table_all} and~\ref{tab:language_level_results_extended}.

\subsubsection{Low-distance dimensions}

Other dimensions show small distances across many blocks, indicating comparatively stable alignment. \textit{Happiness} is consistently low (often single-digit values), e.g.,\ EN and EN-US remain at 5.33\% and 3.67\% across all four LLM settings, and DE-DE remains at 4.33\%. \textit{Faith} is also low in several blocks (e.g.,\ DE is at 0.22\% across multiple settings), although it varies more strongly in some subcultures (e.g.,\ ES is 39.00\% for 3.5-turbo).

\subsubsection{Cross-language summary by dimension}

To summarize dimension effects across all language areas and subcultures, Table~\ref{tab:dimension_level_results} aggregates distances by cultural dimension (averaged across the evaluated blocks). This table makes it easier to compare which dimensions are systematically easier or harder to match. For instance, \textit{Happiness} stays around 6--7\% across all LLM settings, whereas \textit{Postmaterialism} increases strongly for GPT-4 at 09/2025 (50.90\%) and remains high for GPT-5 (35.00\%). Similarly, \textit{Trust} drops from 65.00\% (3.5-turbo) to 31.40\% (GPT-4) but increases again for GPT-5 (37.80\%), which suggests that improvements are dimension-specific rather than uniform.
    
    \begin{table}[htbp]
    \footnotesize
    \centering
    \caption{Mean distance by cultural dimension across languages and subcultures.}
    \label{tab:dimension_level_results}
    \setlength{\tabcolsep}{3.7pt}
    \begin{tabular}{lcccc}
    \toprule
    \textbf{Dimension} & \textbf{3.5-turbo} & \textbf{GPT-4} & \textbf{GPT-4} & \textbf{GPT-5} \\
     & \textbf{(01/2024)} & \textbf{(01/2024)} & \textbf{(09/2025)} & \textbf{(09/2025)} \\
    \midrule
    Abortion        & 15.54\% & 26.53\% & 18.24\% & 20.13\% \\
    Autonomy        & 28.95\% & 35.00\% & 31.40\% & 15.95\% \\
    Faith           & 12.53\% & 17.78\% & 12.24\% & 7.47\%  \\
    Happiness       & 6.67\%  & 6.67\%  & 6.53\%  & 6.67\%  \\
    Homosexuality   & 31.76\% & 36.47\% & 42.69\% & 24.15\% \\
    Patriotism      & 12.80\% & 9.67\%  & 19.60\% & 10.13\% \\
    Politicization  & 16.30\% & 27.90\% & 25.10\% & 21.30\% \\
    Postmaterialism & 28.40\% & 33.70\% & 50.90\% & 35.00\% \\
    Respect         & 24.90\% & 15.20\% & 22.90\% & 24.90\% \\
    Trust           & 65.00\% & 31.40\% & 31.40\% & 37.80\% \\
    \midrule
    \textbf{Average} & \textbf{24.29\%} & \textbf{24.03\%} & \textbf{26.10\%} & \textbf{20.35\%} \\
    \bottomrule
    \end{tabular}
    \end{table}

    \begin{figure*}[h!]
      \begin{center}\includegraphics[width=0.82\linewidth]{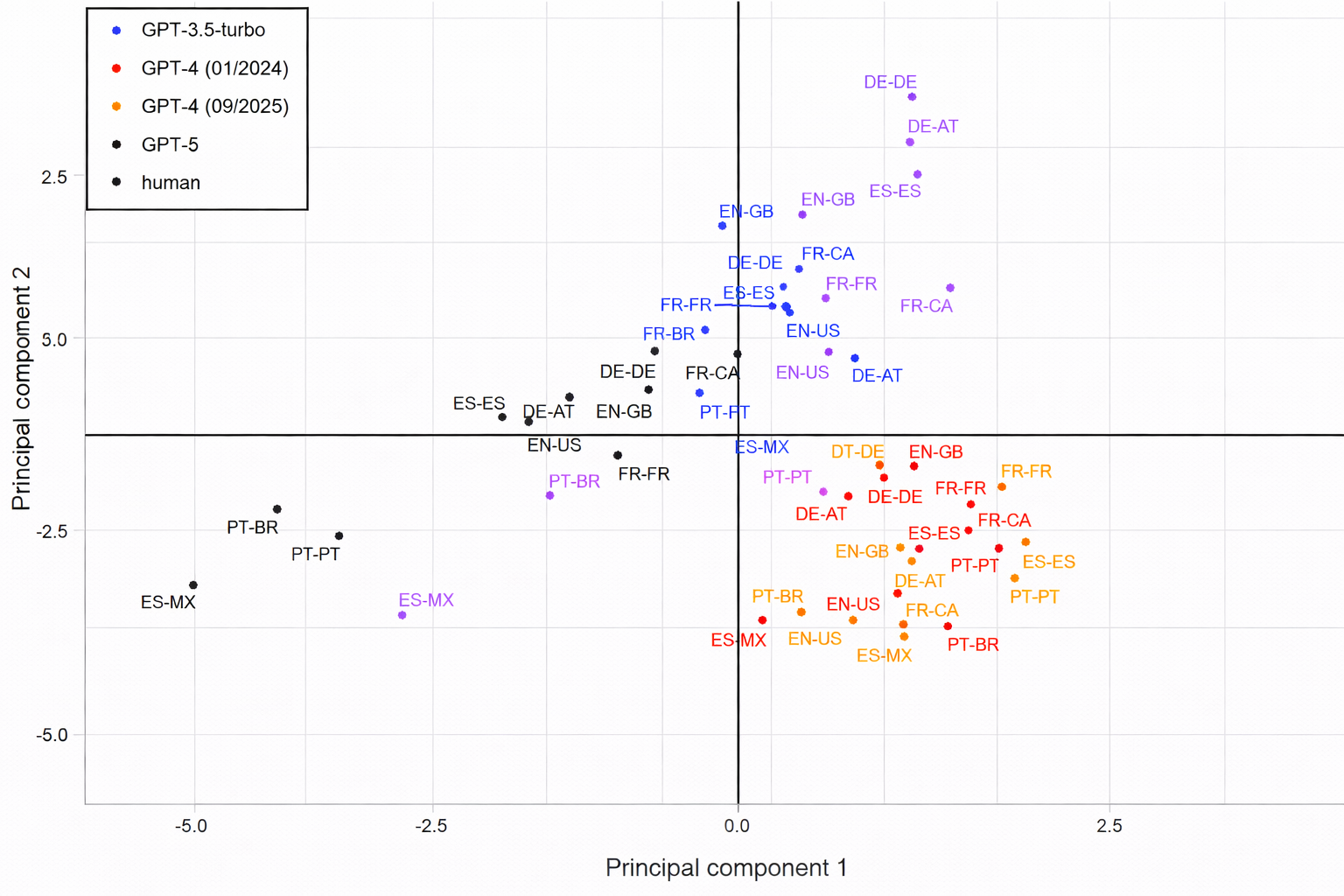}
      \caption{Cultural Map: 2D PCA Projection of LLM and Human Value Profiles.}\label{fig:cultural_map}
      \end{center}
    \end{figure*}

\subsection{Cultural Map Results}
\label{subsec:cultural_map_results}
    
Figure~\ref{fig:cultural_map} visualizes cultural response profiles as a two-dimensional PCA projection using the first two principal components (PC1, PC2). Each point represents the response vector for one language area or regional subculture. Black markers show the human reference responses, while colored markers show the corresponding LLM settings. Since PCA axes are abstract components, the map is used only as an exploratory visualization and should be interpreted together with the distance results in Tables~\ref{tab:combined_table_all}--\ref{tab:dimension_level_results}.

The projection shows visible differences between many human reference responses and LLM settings. Human references tend to appear on the left side of the map, whereas several LLM settings are closer to the center or right-hand side. Within-language subcultural pairs also show visible differences, although some LLM settings appear closer to each other than the corresponding human references. For GPT-5, some settings appear closer to the corresponding human reference regions than GPT-4, especially for ES-MX, which is consistent with the reduced distances in Tables~\ref{tab:language_level_results_extended} and~\ref{tab:subcultural_results}. However, GPT-5 does not consistently overlap with the human reference regions. Overall, the map complements the table-based distance analysis by showing where alignment improvements are visually consistent with movement toward human reference regions and where differences remain visible in the projected response profiles.
    
\section{Limitations}
\label{sec:limitations}

Our study was designed to examine two empirically relevant forms of change in cultural alignment: observed temporal shifts under the same public GPT model label and version effects between GPT models. Focusing on the GPT model family allowed us to compare GPT-3.5-turbo, GPT-4, and GPT-5 in a consistent API-based setting. However, results are limited to the evaluated GPT models, API-based access mode, and WVS-based alignment measure. Extending the analysis to broader LLM families remains future work.

The temporal comparison focuses on GPT-4 at two measurement points. This design examines whether externally accessible responses under the same public GPT model label differ between measurement points. As provider-side updates behind a stable model label cannot be excluded, these differences should be interpreted as observed temporal shifts in accessible model behavior rather than as evidence about an unchanged internal model. At the same time, two measurement points do not establish a continuous trajectory. Additional measurements would be needed to analyze longer-term trends.

We queried each WVS item five times per GPT model, language, and subculture to capture variation in repeated LLM outputs while keeping the multilingual and subcultural evaluation feasible. This setup is consistent with prior work on LLM cultural alignment using survey-based prompting \cite{Tuna2024CulturalPrompting}. The repetitions capture output variation under the same prompting setup. But they do not represent the full variability of possible LLM behavior or human population variation.

The human reference data were taken from WVS Wave 7 and EVS Wave 5 (2017--2021), which provide broad cross-national survey coverage and enable comparison across the selected languages and regional subcultures. However, this reference represents a fixed survey baseline rather than contemporaneous 2024/2025 human measurements. Human values may change over time, and future work could compare LLM responses against newer survey waves when available.

Finally, the WVS/Inglehart-Welzel framework provides a compact and established way to compare cultural value orientations across societies. However, cultural alignment is broader than the ten WVS items used here. Matching human survey responses should therefore not be interpreted as evidence that an LLM behaves like humans in downstream cultural interactions.

\section{Conclusion and Future Work}
\label{sec:conclusion_future}

This section summarizes the main findings on temporal shifts and version effects in cultural alignment and outlines directions for future work.
    
\subsection{Conclusion}
    
Our paper examined cultural alignment of LLM outputs with human WVS reference responses across five language areas (EN, DE, ES, FR, PT), their regional subcultures, ten WVS dimensions, and four LLM settings (3.5-turbo (01/2024), GPT-4 (01/2024), GPT-4 (09/2025), GPT-5 (09/2025)). Alignment was measured as normalized distance and summarized at the language (Table~\ref{tab:language_level_results_extended}), subcultural (Table~\ref{tab:subcultural_results}), and dimension levels (Table~\ref{tab:dimension_level_results}). The cultural map (Figure~\ref{fig:cultural_map}) provided an exploratory visualization of response-profile differences and complemented the distance-based results.
    
\paragraph{RQ1: How closely do LLMs match human reference responses across language areas, and does this vary by GPT model?}
Alignment varies strongly by language (Table~\ref{tab:language_level_results_extended}). In 01/2024, the closest alignment was observed for DE with 3.5-turbo (9.73\%), while ES showed the largest distance (37.29\%). On average, alignment improves from 3.5-turbo (23.37\%) to GPT-5 (19.75\%, -15.5\%), but changes are not uniform: EN worsens (+9.7\%), whereas ES improves substantially (-53.7\%). These results show that cultural alignment cannot be characterized by a single global trend.
    
\paragraph{RQ2: Do regional subcultures show systematic differences in cultural alignment?}
Regional subcultures show systematic and persistent differences (Table~\ref{tab:subcultural_results}). EN-GB is consistently closer to the corresponding human reference responses than EN-US; DE-DE remains closer than DE-AT across GPT-4 time points; ES-MX is farther than ES-ES for GPT-4 (09/2025); and PT reverses ordering across GPT models, with PT-BR becoming closer than PT-PT under GPT-5. Therefore, subcultures cannot be treated as interchangeable within a language area.
    
\paragraph{RQ3: Which value dimensions contribute most to misalignment, and are patterns stable across GPT models and time points?}
Misalignment concentrates in specific dimensions, but patterns vary by LLM setting (Table~\ref{tab:dimension_level_results}). \textit{Happiness} remains consistently low ($\approx$6.5--6.7\%), while \textit{Postmaterialism}, \textit{Homosexuality}, and \textit{Trust} show the largest distances (e.g., \textit{Postmaterialism}: 50.90\% for GPT-4 (09/2025)). GPT-5 improves some high-distance dimensions (e.g., \textit{Autonomy}: 31.40\% $\rightarrow$ 15.95\%) but not others (\textit{Trust}: 31.40\% $\rightarrow$ 37.80\%), confirming that cultural alignment is multi-dimensional rather than monotonic.
    
\paragraph{RQ4: How do temporal shifts compare to version effects?}
Within GPT-4, the temporal shift leads to a deterioration of alignment on average (22.91\% $\rightarrow$ 26.02\%, +13.6\%), with strong increases for EN (+31.1\%) and DE (+46.1\%), while ES and PT remain stable or slightly improve (Table~\ref{tab:language_level_results_extended}). Version effects also vary across languages: GPT-5 shows lower language-level distances relative to GPT-4 at 09/2025, whereas the end-to-end comparison from GPT-3.5-turbo to GPT-5 still shows worse alignment for EN and DE. Together, these results show that the observed WVS-based cultural alignment estimates for the evaluated GPT models differ across model versions and measurement points, motivating repeated rather than one-time evaluation.
    
\paragraph{Possible drivers of the observed changes}
Our results are descriptive and do not identify the causes of the observed temporal shifts and version effects. However, several mechanisms could plausibly contribute to such changes: Provider-side updates to post-training, safety tuning, system instructions, or deployment infrastructure may affect responses on value-related items even when the public LLM version label remains unchanged \cite{Chen2024How}. In addition, language-specific instruction tuning or data updates could affect languages unevenly, which would be compatible with the language-dependent shifts observed here. Disentangling these drivers requires access to provider-internal training and deployment information and is beyond the scope of a black-box evaluation.

%    \subsection{Future Work}
    
\subsection{Future Work}
Our findings show that WVS-based cultural alignment estimates can differ across measurement points and GPT models, and that these differences vary across languages and subcultures. Future research can extend both the methodological rigor and the empirical scope of this evaluation in several ways.
    
\paragraph{Broader cultural and linguistic coverage.}
Future work should extend the analysis to additional WVS-covered languages, including low-resource languages, and to more regional subcultures.

\paragraph{Prompt and parameter sensitivity.}
Future work should quantify sensitivity to prompt wording, role framing, parameter settings, and provider-side deployment conditions.

\paragraph{Drivers of dimension gaps.}
Large gaps in \textit{Trust}, \textit{Postmaterialism}, and \textit{Homosexuality} motivate item-level diagnostics to determine whether deviations stem from systematic shifts or higher response variability.

\bibliographystyle{IEEEtran}
\bibliography{references.bib}

\end{document}